\pdfoutput=1
\documentclass[10pt,twocolumn]{article}

\usepackage[letterpaper,top=0.65in,bottom=0.72in,left=0.67in,right=0.67in,columnsep=0.24in]{geometry}

\usepackage[T1]{fontenc}
\usepackage{newtxtext,newtxmath}
\usepackage{graphicx,booktabs,array,amsmath,microtype,cite,fancyhdr,url}
\usepackage[font=small,labelfont=bf,labelsep=period]{caption}
\usepackage{dblfloatfix}

\graphicspath{{figures/}}

\makeatletter
\renewcommand\section{\@startsection{section}{1}{\z@}
{1.0ex plus .3ex minus .2ex}{.55ex}
{\centering\normalfont\bfseries\MakeUppercase}}

\renewcommand\subsection{\@startsection{subsection}{2}{\z@}
{.85ex plus .2ex minus .2ex}{.35ex}
{\normalfont\itshape}}
\makeatother

\title{\vspace{-0.55in}
\includegraphics[width=120mm]{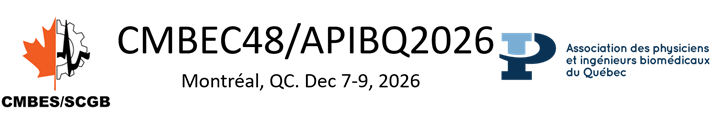}\\[0.32in]
\bfseries\Large Integrating Large Language Models with Decentralized Robotic
Control for Complex Manipulation in Healthcare Environments}

\author{\normalsize
Aydin Saberi$^{1}$, Maryam Hosseini$^{1}$, and Arash Mohammadi$^{1}$\\[-1pt]
{\itshape\fontsize{9}{11}\selectfont
$^{1}$Cybersecurity and Intelligent Systems Engineering,
Concordia University, Montreal, Canada}}

\date{}

\begin{document}

\maketitle
\thispagestyle{fancy}
\vspace{-1.5em}

\begin{abstract}
\noindent Assistive robots capable of understanding natural language
instructions and performing complex manipulation tasks have the
potential to enhance human--robot interaction in healthcare and
rehabilitation environments. This work presents the evolution of the
Embodied Large Language Model-enabled Robot (ELLMER) framework, which
integrates GPT-4o with a Retrieval-Augmented Generation (RAG)
architecture to enable a Kinova Gen3 robotic arm to execute long-horizon
tasks based on verbal commands. The original framework was developed
using ROS 1 and demonstrated the feasibility of autonomous task
execution for complex manipulation scenarios, such as beverage
preparation and object arrangement. In this work, we migrate the ELLMER
architecture to ROS2 Jazzy and introduce a modular decentralized design
with dedicated components for vision processing and
task planning. This redesign aims to improve system extensibility,
maintainability, and integration with modern robotic platforms while
supporting real-time multimodal interaction. The developed system is
evaluated via the faithfulness score metric through different
representative assistive robotic tasks illustrating potentials of the
proposed redesigned ELLMER framework.
\end{abstract}

\bigskip
\section*{INTRODUCTION}

The quest for truly "intelligent" robotic systems has recently shifted
from abstract cognitive computations to the paradigm of embodied
cognition, where a machine's ability to reason is intrinsically linked
to its physical interaction with the environment \cite{lisondra2026embodied}. While traditional
robotic frameworks have relied on rigid, pre-programmed responses for
task execution, modern assistive robotics requires a "step change" in
adaptability to navigate unpredictable, unstructured settings. The
original ELLMER (Embodied Large Language Model-enabled Robot) framework
addressed this by establishing a synergy between the linguistic
reasoning of GPT-4 and a dynamic Retrieval-Augmented Generation (RAG)
architecture, allowing for the successful execution of complex,
long-horizon tasks such as coffee preparation and intricate plate
decoration in a ROS1 environment \cite{mon2025embodied}.

Building upon this foundation, this study presents a critical
architectural transition of the ELLMER protocol to ROS2 Jazzy, a shift
designed to leverage the enhanced stability, security, and real-time
performance standards of modern robotic middleware. Central to this
transition is a decentralized, node-based architecture that segregates
the system's computational graph into modular primitives for vision
(Grounded-SAM), force feedback from the arm's driver through ROS2\_control, and core planning. This
modularity not only improves system scalability but also facilitates the
integration of multimodal feedback loops (s\textsubscript{\emph{visual}}
and s\emph{\textsubscript{force}}), ensuring that high-level
"cognition" remains grounded in low-level sensorimotor reality. By utilizing an OpenAI-powered RAG pipeline \cite{lewis2020retrieval} through Haystack-AI, our
framework dynamically retrieves contextually relevant motion functions
from a curated knowledge base, transforming natural language queries
into executable Python 3 trajectories in real-time \cite{liang2023code}. This approach allows
the robot to move beyond static instruction-following, enabling it to
interpret abstract human intents and adapt to environmental
perturbations through high-frequency updates to end-effector position
and orientation. As we expand the system's deployment to
broader assistive use cases, this ROS2-native architecture provides the
necessary infrastructure for robust scientific validation, utilizing
standardized benchmarks such as Answer Faithfulness
to measure the framework's reliability across diverse
task sets. Consequently, this study establishes a flexible,
hardware-agnostic protocol for the next generation of intelligent
machines capable of one-shot task completion in the face of real-world
uncertainty.

\bigskip
\section*{METHODS}

The ELLMER framework is implemented using a Kinova Gen3 7-DOF ultra-lightweight robotic arm integrated with a Robotiq 2F-85 adaptive
gripper. The system is powered by a high-performance workstation running
Ubuntu 24.04 and ROS2 Jazzy Jalisco, utilizing a modular architecture
to bridge high-level AI reasoning with low-level sensorimotor control.

\bigskip
{\fontsize{10}{12}\selectfont{\underline{Hardware \& Software architecture}}

The primary sensor suite consists of an Orbbec Femto Bolt RGB-D camera. The Femto Bolt was selected as the optical successor to the Azure Kinect DK, 
offering optimized Depth-to-Color (D2C) accuracy with a mean error of 
less than 2 pixels. Furthermore, the architecture balances physical and 
computational efficiency; the Kinova arm maintains a low power profile 
(\textasciitilde{36W}) while the high-performance workstation 
(\textasciitilde{225W}) handles intensive AI inference. To manage 
high-bandwidth data streams and prevent buffer backlogs, all vision and force subscribers utilize a sensor\_data QoS profile to ensure the 
processing of only the most recent frames. The software
stack relies on the official Kinova kortex\_driver to establish a 1kHz
joint update frequency during regular motion.

\subsection*{\underline{Software Environment \& Dependencies}}

The decentralized framework is implemented within Ubuntu 24.04 running ROS2 Jazzy Jalisco, with core logic written in Python 3.12 and real-time, safety-critical force processing executed via the Gen 3's built-in external wrench evaluator from the 7 torque sensors along its joints. Zero-shot object perception is facilitated by PyTorch 2.4 using a Grounded-SAM pipeline, which pairs GroundingDINO (utilizing a bert-base-uncased text encoder) with MobileSAM for high-precision segmentation masks. Spatial depth-to-color alignment and 3D coordinate processing are performed using Open3D and OpenCV. High-level cognitive reasoning and motion-primitive retrieval are orchestrated via the Haystack-AI framework, utilizing an OpenAI Generator integrated with GPT-4o and backed by an InMemoryDocumentStore. Hardware interface layers leverage the Orbbec SDK K4A wrapper for intrinsics mapping and the official Kinova kortex\_driver to maintain a stable 1kHz joint command frequency. Force-sensitive motions such as pouring swap to twist control, the loop was comparatively measured by the driver to be at 40 Hz.

\subsection*{\underline{System Calibration \& Workspace Setup}}

To ensure high-precision interaction between the Orbbec Femto Bolt and the Kinova Gen3, a unified coordinate system must be established. The calibration procedure aligns the camera's optical frame with the robot's stationary base frame using a 14 cm AprilTag (tagStandard41h12) as a spatial intermediary. During the initialization phase, the calibration node detects the tag's pose relative to the lens, while the physical distance from the robot base to the tag center (\textit{T\textsubscript{AR}}) is manually measured to provide a rigid ground truth. The resulting \emph{P\textsubscript{R}} is the object coordinate in the robot’s base frame, which is dispatched to the Planner Node represented by
\begin{equation}
    P_{R} = T_{AR} \times ((T_{CA})^{-1} \times P_{C}), 
\end{equation}
where \emph{T\textsubscript{AR}} is the static transformation matrix from the AprilTag to the robot base incorporating the measured X-offset, 
\emph{T\textsubscript{CA}} is the camera-to-AprilTag transformation matrix calculated via the dt apriltags detector; its inverse is used to express a camera-frame object coordinate in the tag's frame prior to applying the X-offset for \emph{T\textsubscript{AR}}, and \emph{P\textsubscript{C}} is the 3D coordinate of a detected object in the camera’s optical frame.

Across 30 frames, the calibrated tag position varied by about 0.04 mm and its orientation by less than $0.1^{\circ}$, and the depth sensor agreed with the tag-derived distance to within 1–2 mm, well inside the camera's specified depth error of under 12 mm at this working distance. Once calibrated, the robot operates within a safety-clamped workspace defined by the boundaries $x=[0.0,1.1]$, $y=[-0.3,0.3]$, and $z=[0,1.0]$ (meters). Any target coordinates published outside these bounds are automatically rejected by the motion primitives to prevent collisions with the workstation or table.

\subsection*{\underline{Vision Pipeline \& 3D Voxel Projection}}

The vision module employs a zero-shot Grounded-Segment-Anything (Grounded-SAM) pipeline for hardware-agnostic object detection.
GroundingDINO identifies target objects based on natural language classes, which are then passed as bounding box prompts to MobileSAM to
generate high-precision segmentation masks. To accommodate the H80° V51°
Field of View of the Orbbec hardware, the system subscribes to dynamic
CameraInfo metadata to extract factory-calibrated intrinsics (fx, fy,
cx, cy) at runtime. Segmented 2D pixels are projected into 3D space using a pinhole camera
model, where a median filter is applied to the depth mask to identify a
robust center point, mitigating inaccuracies from mask fragmentation \cite{giuili2024oracle}.
These camera-relative coordinates are transformed into the robot's base
frame using a homogeneous transformation matrix loaded from a calibrated JSON configuration. To map the target's visual boundaries to a physical workspace, the 2D pixel coordinates of the segmented object center are projected into the 3D coordinate frame of the camera to determine its spatial coordinates relative to the lens (x\textsubscript{cam}, y\textsubscript{cam}). This can be expressed as
\begin{equation}
    x_{cam} = \frac{ (u - c_x) \times z}{f_x}, y_{cam} = \frac {(v - c_y) \times z}{f_y},
\end{equation}
where (\textit{u, v}) represent the pixel coordinates obtained from the MobileSAM segmentation mask. Moreover, (\textit{f\textsubscript{x}, f\textsubscript{y}}) and (\textit{c\textsubscript{x}, c\textsubscript{y}}) are focal lengths and principal points, respectively, extracted from the Orbbec Femto Bolt's factory-calibrated CameraInfo metadata. In addition, \textit{z} denotes the depth value in meters, scaled from the hardware's native Z16 millimeter format. This projection is essential for isolating the object's geometric center relative to the lens. The camera-relative coordinates are converted into the global robot frame (\textit{P\textsubscript{robot}}) through a 4 x 4 homogeneous transformation matrix modeled by
\begin{equation}
 P_{robot} = M_{trans} \times P_{camera}, 
\end{equation}
where \emph{M\textsubscript{trans}} represents the 4 x 4 transformation matrix loaded from the calibrated JSON file, and \emph{P\textsubscript{camera}} denotes the homogeneous vector [x\textsubscript{cam}, y\textsubscript{cam},  z\textsubscript{cam}]\textsuperscript{T}.

This matrix is derived during the calibration phase using a 14 cm AprilTag (tagStandard41h12) to calculate the spatial offset between the camera lens and the robot base, ensuring precise grasping.

\subsection*{\underline{Force Feedback Integration}}

Unlike the original ELLMER, which read an external ATI force/torque transducer, this port uses the Gen3's built-in external wrench at the tool, which the arm computes from the torque sensors in its seven joints. To expose this in ROS2, the C++ hardware interface of the Kortex ROS2 control driver was extended to export the wrench as state interfaces, published by the standard force-torque sensor broadcaster. Communication with the arm thus stays in the driver's compiled control loop, while the pouring logic runs as a Python primitive in the planning node. The arm updates the estimate only in Kortex's single-level servoing mode, so the pour is executed as a velocity (twist) command, during which the wrench was received at  40 Hz.

The joint-torque estimate has a pose-dependent error of about 0.2 N per degree of wrist rotation, which over a full tilt exceeds the weight change of a typical pour. Instead of resolving the force into the base frame, the primitive therefore uses the force magnitude and subtracts a reference recorded beforehand with the empty container at the same pour station:
\begin{equation}
  r(\theta) = [\|F(\theta)\| - \|F_{0}\|] - r_{ref(\theta)},
\end{equation}
where $\theta$ is the tilt angle measured on joint 7, $F_{0}$ is the wrench averaged over a settling period with the container upright, and $r$\textsubscript{ref($\theta$)} is the same quantity recorded with the empty container. Pouring lowers the held mass and drives $r$ negative. The tilt stops when r stays below $-1.0$~N for 0.3s, and the container is then returned upright. In preliminary weighed trials with a granular material ($n$ = $[N]$), the method detected every complete pour, and upright readings before and after pouring estimated the poured mass to within about $\pm$20 g.

\subsection*{\underline{Language Processing \& RAG Brain}}

The "intelligence" of the system is facilitated by a
RAG pipeline \cite{lewis2020retrieval} built on the Haystack-AI
framework. User voice commands are transcribed via a dedicated audio
node and processed through an OpenAI Generator using the GPT-4o model.
Rather than relying on a static context window, the RAG brain queries a
curated markdown knowledge base (custom\_knowledge.md) containing
validated Python-based motion primitives. This pipeline decomposes abstract requests into a sequence of executable 
code blocks which are dispatched to the Planner Node. A mandatory 
synchronization guard is implemented to block code execution until the 
physical hardware confirms a successful action, ensuring safe operation 
in unpredictable environments. The system quantifies the contextual 
relevance of a user command by calculating the cosine similarity between 
the embedded user query vector and the vectorized segments of the motion 
primitive knowledge base. This retrieval method ensures that even abstract 
commands (e.g., 'I'm tired') correctly trigger high-similarity matches 
for relevant tasks like coffee preparation. 

\vspace{0.5cm}
\section*{RESULTS \& DISCUSSION}
\subsection*{\underline{Programmatic Compliance and Safety Metrics}}

The technical reliability of the modular ROS2 architecture is evaluated using the exact benchmark of 80 complex natural language queries used in the original Ellmer Protocol. Unlike the results of its predecessor, which utilized positional NRMSE to measure error against static coordinate targets, this study establishes the Strict Success Rate as the primary validation metric for modular LLM planners. This paradigm shift is necessitated by the transition from static spatial planning to Semantic Intent Planning. Because the ROS2-native stack utilizes dynamic variable resolution to resolve real-time robot states (e.g., robot.current\_position) and vision targets only at runtime, generation-time NRMSE comparison against a fixed dataset is mathematically obsolete for evaluating cognitive intent. Furthermore, this metric provides a direct, programmatic validation of the framework's 
capacity for "one-shot" task completion; the RAG-enabled planner successfully synthesized syntactically flawless and safety-compliant Python trajectories on its very first attempt, with zero compilation crashes or runtime execution halts. The Strict Success Rate at 100\% adherence also demonstrates the practical stability of the decentralized graph, ensuring that every individual motion command is immediately succeeded by a hardware-blocking synchronization guard while also maintaining the physical safety bounds of the robotic arm. The modular pipeline prevents overlapping trajectory dispatches and race conditions, securing deterministic physical execution in unconstrained environments.

\noindent
\begin{minipage}{\linewidth}
\begin{center}
\captionof{table}{Evaluation Metrics across 80 Queries (n=3)} 
\label{tab:metrics} 
\scriptsize                       
\setlength{\tabcolsep}{3pt}       
\renewcommand{\arraystretch}{1.05} 
\vspace{-0.5em}                   

\begin{tabular}{|p{0.24\linewidth}|p{0.18\linewidth}|p{0.46\linewidth}|} 
\hline 
\textbf{Metric} & \textbf{Result} & \textbf{Metric Description} \\ \hline

Valid Python Syntax & 100\% & \raggedright ROS2 Code Executability: Every response extracted from markdown parses as standard Python without \texttt{SyntaxError}. \tabularnewline \hline

Safety Constraint Met & 100\% & \raggedright Protocol Adherence: Every single generated code block contains safety constraint calls after every movement command. \tabularnewline \hline

Strict Success Rate & 100\% & \raggedright System Reliability: Satisfies both valid syntax and the safety constraint simultaneously. \tabularnewline \hline

Average Faithfulness & 0.9037 $\pm$ 0.0109 & \raggedright Semantic Adherence (0.0 to 1.0) evaluated against custom knowledge. \tabularnewline \hline

Average Latency & 2.1066s $\pm$ 0.0971s & \raggedright Real-time Viability of the modular ROS2 pipeline. \tabularnewline \hline

\end{tabular} 
\end{center}
\end{minipage}
\vspace{0.5em}

\subsection*{\underline{Semantic Faithfulness and Comparison}}

The semantic accuracy of the RAG pipeline is measured using a deterministic LLM-as-a-judge. This decision was made to emulate an identical method of capturing faithfulness scores to the Ellmer Protocol. To ensure scientific reproducibility and eliminate stochastic variance, both the planner and the judge LLMs were configured with a temperature of 0.0, enforcing greedy decoding. The reported variance reflects natural API non-determinism across three independent runs rather than parameter sampling variance. The results from these runs (comprising individual faithfulness scores of 0.9163, 0.8987, and 0.8963) display that the system achieved a mean faithfulness score of 0.9037 $\pm$ 0.0109. This result represents a performance peak for the modular architecture, effectively matching and slightly surpassing the 0.88 faithfulness baseline established by the original ELLMER protocol. This design successfully preserves LLM semantic reasoning and accuracy across all tasks while maintaining flexibility for changes in live environments that require zero-shot reasoning capabilities.

\subsection*{\underline{Discussion of Architectural Evolution}}

These results demonstrate that the inherent "reasoning penalty" typically associated with decentralized, modular robotic stacks - where increased abstraction often leads to lower semantic adherence - can be entirely mitigated by leveraging modern foundational models like GPT-4o. While the original framework required monolithic, end-to-end embodied architecture \cite{driess2023palm,zitkovich2023rt} (similar to PaLM-E and RT-2) to maintain high faithfulness, the ROS2 implementation achieves superior system scalability without sacrificing logical precision. Furthermore, the improved tokenizer efficiency and architecture of GPT-4o resulted in significantly lower inference latency (\string~2.1s) compared to the legacy protocol’s recorded average of \string~9.4s. Notably, the successful combination of 100\% programmatic safety and high semantic faithfulness proves that the modular framework is technically viable for physical deployment in unpredictable environments. The robust performance of the vision and force-feedback pathways validates the "hardware-agnostic" design philosophy of the migrated ELLMER protocol. Because 
the Grounded-SAM vision pipeline performs open-set object detection and pixel-level segmentation entirely in 2D image space, the system remains free from manipulator-specific 3D models or custom CAD databases. Given that the spatial coordinates are dynamically projected into the global frame using 
interchangeable $4\times4$ homogeneous transformation matrices; consequently, adapting 
the entire framework to a different robotic platform or camera mount requires zero modification to the core software architecture, necessitating only a localized update to static configuration files. Concurrently, the "real-time" performance standards demanded by modern assistive tasks are directly secured by the decentralized ROS2 nodes. Real-time behaviour in the port is split across two layers. Joint-level control runs inside the compiled ROS2\_control loop of the Kinova driver, which exchanges joint states and commands at 1 kHz. Task-level logic, including the force-monitored pour, runs in Python within the planning node. During pouring, the arm's force estimate was available at 40 Hz, a limit set by the driver: in twist mode, the driver issues a blocking gripper request on every cycle. At the pour's tilt rate of about 9$^{\circ}$/s, this corresponds to under 0.5° of rotation per sample, fine-grained relative to the 0.3 s confirmation window of the stop rule. Sending the gripper command only when it changes is expected to raise this rate substantially. A comparative analysis reveals that the 77.66\% reduction in latency is primarily driven by the transition to the GPT-4o model, rather than the ROS2 middleware migration itself. Besides the optimized architecture and tokenizer of the model, the enhanced throughput and prompt caching play a decisive role in achieving this improvement. However, the core engineering contribution of the proposed ROS2 architecture lies in its ability to 
guarantee physical execution stability despite variable API latency. The combined architectural design ensures that safety-critical force clamping remains active and responsive to environmental perturbations, completely insulated from the non-deterministic multi-second inference freezes of the high-level LLM planner.

\bigskip
\section*{CONCLUSION}

This study successfully evolved the ELLMER framework by migrating its core architecture to ROS2 Jazzy. To overcome the limitations of monolithic system designs, a modular, decentralized architecture was introduced, featuring dedicated nodes for vision processing, force feedback, and core task planning. By integrating GPT-4o with a RAG pipeline, the system reliably grounds natural language instructions and translates abstract human intents into executable Python trajectories for a Kinova Gen3 robotic arm.  Crucially, the redesigned framework achieved near-zero error during deployment, maintaining a 100\% strict success rate for both valid Python code syntax and mandatory safety constraint adherence. Despite the inherent abstractions introduced by a decentralized stack, the system effectively eliminated the semantic "reasoning penalty," yielding an average faithfulness score of 0.9037  and drastically reducing inference latency to approximately 2.1066s  seconds. These results demonstrate that it is highly viable to implement a modern, secure robotic architecture while simultaneously expanding the spectrum of complex, long-horizon tasks available. Because of the decentralized node structure, this expanded capability requires minimal modifications to most sections of the code. The future work for this study will involve an expansion in achievable tasks while reducing the hardware constraints required for real-world physical environments, inching closer to a reality with high robotic performance in a wider scope of duties across multiple industries. Ultimately, this work establishes a robust, hardware-agnostic protocol that significantly enhances real-time multimodal human-robot interaction for future healthcare and rehabilitation environments.}

\fontsize{8}{9}\selectfont
 \bibliographystyle{IEEEtran}
 \bibliography{reff}

\end{document}